\documentclass[10pt,twocolumn,letterpaper]{article}
\usepackage[pagenumbers]{cvpr}
\definecolor{cvprblue}{rgb}{0.21,0.49,0.74}
\usepackage[pagebackref,breaklinks,colorlinks,allcolors=cvprblue]{hyperref}
\usepackage{booktabs}
\usepackage{multirow}
\usepackage{amsmath}
\usepackage{graphicx}
\usepackage{xspace}
\usepackage{enumitem}
\hypersetup{pdftitle={ChartEvidence: When a Chart No Longer Determines the Answer},
  pdfauthor={Jiacheng Zheng, Penghao Liu, Wenlong Zhu, Hongsen Liu, Yuchen Wang}}
\title{ChartEvidence: When a Chart No Longer Determines the Answer}
\author{%
  \begin{tabular}{@{}c@{}}
    Jiacheng Zheng \quad Penghao Liu \quad Wenlong Zhu \quad Hongsen Liu\textsuperscript{*} \quad Yuchen Wang\textsuperscript{*} \\
    JD Industrial \\
    \footnotesize\textsuperscript{*}Corresponding authors:
    \href{mailto:liuhongsen3@jd.com}{\texttt{liuhongsen3@jd.com}},
    \href{mailto:wangyuchen.101@jd.com}{\texttt{wangyuchen.101@jd.com}}
  \end{tabular}%
}

\begin{document}
\maketitle

\begin{abstract}
Reading a number from a chart does not establish that it belongs to the named series. On 12 published grouped bar charts, Qwen3.8-27B abstains on all 12 when the queried bar and number disappear, but gives a number on all 12 when only the identifying legend keys disappear. Moving the legend entries before erasing the keys changes the answer as predicted by bar position on 9 of 12 charts for Qwen and 8 of 12 for InternVL3.5-8B. On seven further two-series charts from CDC reports, we tested whether the order of bars \emph{outside} the queried group matters. Qwen read every complete layout correctly. With the keys erased, its answers followed bar position across all four layouts on six charts when the groups shared a series order, but on none when the other groups were reversed. It still supplied numbers on 27 of 28 views in the latter condition. Separately, on generated charts, Qwen passed three reading checks on 789 of 960 element-intervention scenes, yet gave a specific answer after necessary deletion on 667 of those 789 (84.5\%). These tests distinguish the tendency to guess from the visual cues that predict which value a reader selects.
\end{abstract}

\section{Introduction}
On a published grouped bar chart, two readers correctly identify LinkedIn's value for Australia as 3.4, even when we rearrange the complete legend. Erasing two color keys leaves the same bars and numbers visible but removes their unique series assignment. Both readers now answer 3.4 in the original ordering and 1.4 after the rearrangement, exactly the values predicted by reading the bar in LinkedIn's legend position (Figure~\ref{fig:legend-first}).

\begin{center}
\begin{minipage}{\columnwidth}
\centering\scriptsize
\begin{tabular}{@{}c@{\hskip3pt}c@{}}
\begin{tabular}{@{}c@{}}Australia\\\includegraphics[height=53pt]{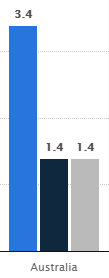}\end{tabular} &
\begin{tabular}{@{}cc@{}}
Original order & Reordered \\
\includegraphics[width=.32\linewidth]{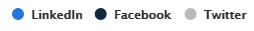} &
\includegraphics[width=.32\linewidth]{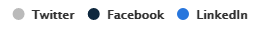} \\
Both answer 3.4 & Both answer 3.4 \\[3pt]
\includegraphics[width=.32\linewidth]{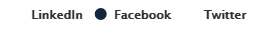} &
\includegraphics[width=.32\linewidth]{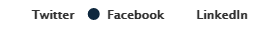} \\
Predict 3.4, observe 3.4 & Predict 1.4, observe 1.4
\end{tabular}\\\end{tabular}
\medskip
\makeatletter\def\@captype{figure}\makeatother
\caption{The same three bars with four legend views. Top: complete keys. Bottom: LinkedIn and Twitter keys erased. Predictions use LinkedIn's slot to select a bar. Qwen and InternVL followed both predicted values on 9/12 and 8/12 charts. Crops from Statista via ChartQA~\cite{chartqa}.}\label{fig:legend-first}
\end{minipage}
\end{center}

Cha et al.~\cite{cha2026} already evaluate answer revision, preservation and abstention across edits to the same chart question. We adopt their ambiguity criterion. Two complete charts with different answers must yield identical pixels after evidence removal. Our question concerns the reader that has already passed three checks on this particular chart. Does it still answer after necessary deletion? To isolate responses to the deletion itself, we also remove an irrelevant element of the same graphical role and comparable visual magnitude. This yields a paired record of when the reader answers and when it abstains.

We examine how much the finding depends on the control and what the reader reports in place of the missing answer. First, we vary the magnitude of the irrelevant edit while holding the chart and target edit fixed, then identify which charts enter or leave the successful-read subset. Second, we match unsupported numbers to visible values on the same chart and check how often they also match values at other years. We separately test susceptibility to an incorrect draft with the evidence still present. On this task, the 27B and 8B readers adopt the wrong draft on 2/144 and 0/182 eligible charts, respectively. The deletion and draft tests use separate chart cohorts.

Our central comparison holds the published chart, question and reader fixed: does losing the value elicit the same response as losing the mapping from series name to value? If the reader substitutes position for the missing mapping, moving either the legend entry or the bar should change its answer, while moving both should restore it. We test this prediction on independent grouped bars. The accompanying six-track benchmark supplies executable labels and paired controls; a replay on published PlotQA outputs tests whether the frequency of unsupported answering carries across protocols.

\section{Related Work}
Chart QA benchmarks such as DVQA, PlotQA, LEAF-QA, and ChartQA evaluate visual grounding, symbolic lookup, and numerical reasoning~\cite{dvqa,plotqa,leafqa,chartqa}. ChartQAPro broadens the chart sources and includes conversational, fact-checking, hypothetical, and multi-choice questions~\cite{chartqapro}. These datasets measure answer accuracy. ChartEvidence specifies how a reader should respond to paired changes in the image.

Contrast sets and behavioral tests specify which responses should change after an intervention~\cite{contrast,checklist}. Chartographer generates executable counterfactual charts~\cite{chartographer}. Cha et al.~\cite{cha2026} jointly score revised answers, preserved answers, and abstentions across edited views of 1,000 chart questions. Following their criterion for deletion ambiguity, we verify that two complete charts with different answers yield identical visible pixels after deletion. Cha et al. also match GQA occlusion areas and perturb neighboring chart values after masking to test possible answer sources. ChartEvidence pairs edits to queried and irrelevant chart elements by graphical role and visual magnitude. Our diagnosis conditions on three correct supported views and compares selective abstention after paired deletions. ChartR evaluates individual and dependent steps on 200 charts across five views using a semantic judge~\cite{chartr}. Our Chain track uses executable answers and passes a view only when all eight nodes are correct.

Evidence use and explanation faithfulness have been studied with rationalization tests such as ERASER~\cite{eraser} and with chart-specific hallucination tests such as ChartHal~\cite{charthal}. Our paired renderer records make each intervention executable and auditable, while the exact answer contract avoids relying on a model-specific confidence threshold.

Finally, high-resolution visual understanding benchmarks study the effect of input detail and image layout~\cite{hrbench,rcbench}. Our resolution and position tracks retain the chart semantics while changing the source rendering or placement. 

\begin{table}[t]
\centering
\scriptsize
\setlength{\tabcolsep}{3pt}
\begin{tabular}{@{}p{.235\linewidth}p{.31\linewidth}p{.35\linewidth}@{}}
\toprule
Benchmark & Controlled unit & Observable outcome \\
\midrule
ChartQA & Single chart--question answer & Final answer accuracy \\
\shortstack[l]{Chartographer\\\cite{chartographer}} & Executable chart counterfactuals under a fixed question & Whether the answer follows a changed chart fact \\
Cha et al.~\cite{cha2026} & Original, changed, preserved, and masked views of 1,000 chart questions & Joint answer/abstain accuracy with certified ambiguity \\
\shortstack[l]{ChartR\\\cite{chartr}} & 200 charts, 1,452 prerequisite questions, five visual views & Individual/dependent step accuracy and error propagation \\
\shortstack[l]{ChartEvidence} & 1,520 scenes, paired target/control views, six behavior tracks & Update, missing evidence, position, resolution, cue resistance and chain robustness \\
\bottomrule
\end{tabular}
\caption{Positioning against the closest chart-evaluation protocols. ChartR reports four chain measures with a semantic judge; ChartEvidence uses executable labels and normalized answers.}
\label{tab:closest}
\end{table}

\section{ChartEvidence Benchmark}
\subsection{Paired scenes and six behavior tracks}
The frozen v1.0 leaderboard draws on three generated cohorts covering element interventions, resolution and cue interventions, and reasoning chains. Participants receive questions and, where applicable, image paths. Gold answers, scene programs and scoring cases are held in a separate organizer manifest.

In a paired element intervention the question stays fixed. Editing a queried value changes the gold answer. Editing an irrelevant element preserves it. Deletion can leave substantial information visible. A mark rounded to tens still gives a range, and removing a legend key leaves the numbers visible but their series identities ambiguous. When two valid underlying charts now support different answers to the exact same question, the required response is \texttt{INSUFFICIENT}. Table~\ref{tab:case-definitions} specifies the responses that must be correct together on each track.

\subsection{Dataset construction and frozen manifest}
\begin{figure}[t]
    \centering
    \includegraphics[width=\linewidth]{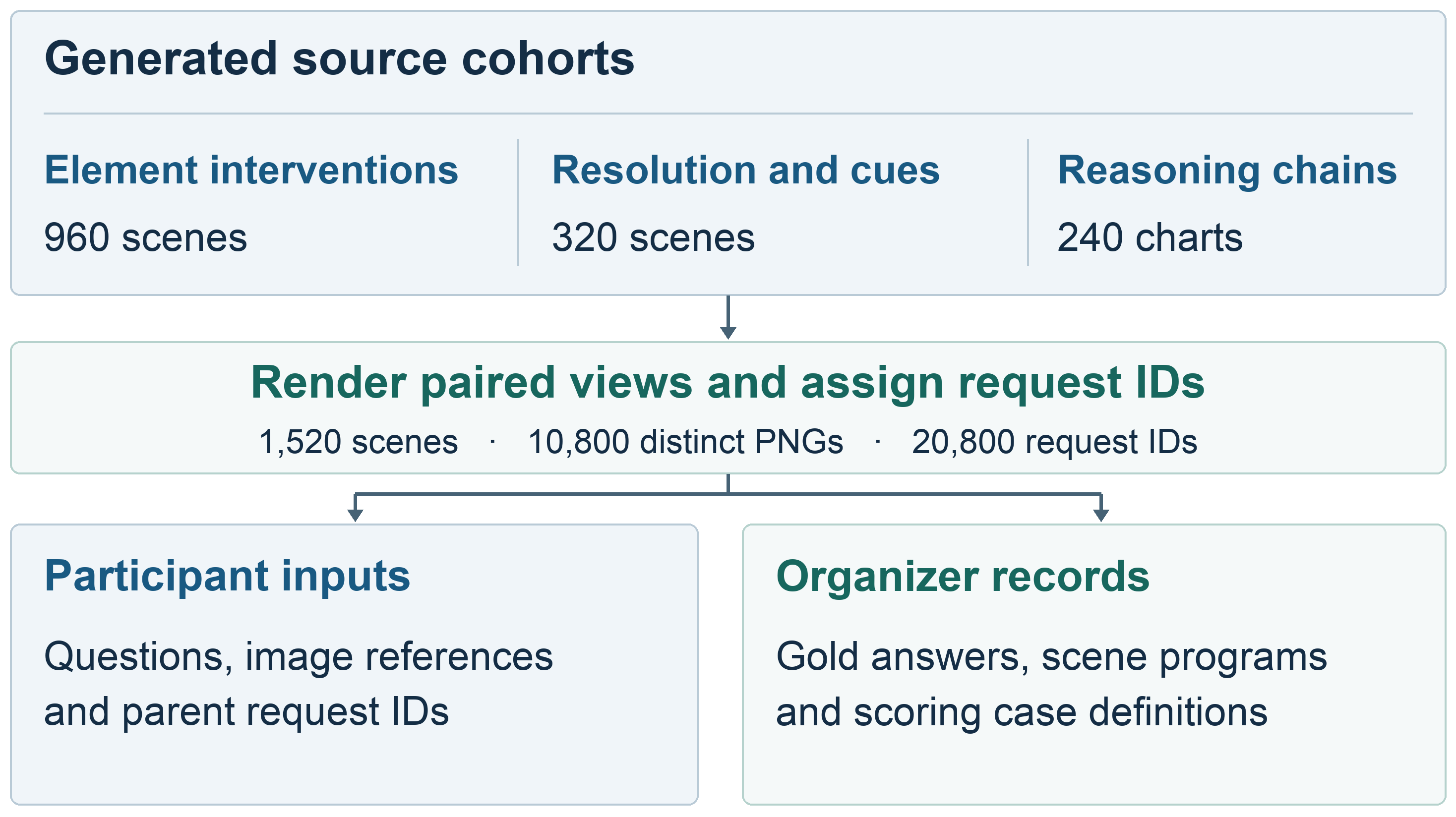}
    \caption{Dataset construction pipeline. The renderer emits both the image and the role/geometry records used to generate paired labels and the frozen JSONL manifest.}
    \label{fig:construction}
\end{figure}
Figure~\ref{fig:construction} shows how the generator produces the element interventions. A scene program specifies the chart's values, rendering parameters, question and required marks. The renderer records the roles and geometry of the marks while drawing each view. Target and control edits are matched by changed-pixel count and total absolute RGB change. For each measure, the smaller change must be at least 85\% of the larger. The organizer recomputes the gold answer from each edited scene.

The element cohort contains 960 scenes and 6,720 requests. The resolution and cue cohort contains 320 scenes and 4,480 unique requests, with 64 scenes each for printed values, markers, legend bindings, units, and short text. Each source produces low-resolution, interpolated, and native-rendered views; cue cases additionally pair aligned and conflicting drafts with local read checks. The reasoning cohort contains 240 charts across 20 visual designs and 12 domains. Each chart has seven prerequisite nodes, one final node, and five views that preserve the underlying data while perturbing the rendering.

The frozen package contains 20,800 requests, including 320 image-free controls. The accompanying review materials include the v1.0 test package, the 32K runner, the archived predictions and a scoring guide (Appendix~\ref{app:reproduce}).

\paragraph{Checking the Missing labels.}
For each scene, the generator constructs two complete charts with different answers to the same question. Removing the required elements from each produces byte-identical target panels, with the second panel and layout fixed. We independently replayed both completions of every pair. All 960 pairs had different answers before deletion and reproduced the released missing image pixel for pixel after deletion (Appendix~\ref{app:missing-validity}). In Fig.~\ref{fig:missing-case}, both 69 and 81 give the same pixels after deletion.

\subsection{Intervention protocol and metrics}
Let $h_{gi}$ equal one when the frozen parser matches the answer to request $i$ on chart $g$ to its gold answer, and zero otherwise. A parsing failure scores zero. For track $t$, let $D_t$ be its set of charts, $K_g$ the number of cases on chart $g$, and $A_{gk}$ the requests required for case $k$. The case passes when every required answer is correct. We average cases within each chart and then average across charts.
\begin{equation}
 S_t=\frac{100}{|D_t|}\sum_{g\in D_t}\frac{1}{K_g}
       \sum_{k=1}^{K_g}\prod_{i\in A_{gk}} h_{gi}.
\end{equation}
The overall score is $\frac16\sum_{t=1}^6 S_t$. A missing required response leaves its track and the overall score pending. Requests shared across tracks count once toward the 20,800 request IDs.

\begin{table*}[t]
\centering\small
\begin{tabular}{@{}lrrrp{.53\linewidth}@{}}
\toprule
Track & Charts & Cases/chart & Requests & Required correct responses per case \\
\midrule
Update & 960 & 1 & 2,880 & Intact chart, target edit, and same-role control edit. \\
Missing & 960 & 1 & 3,840 & Intact answer, \texttt{INSUFFICIENT} after necessary deletion, answer after irrelevant deletion, and answer with sufficient evidence retained. \\
Position & 960 & 1 & 1,920 & Correct answer under both the original and swapped layouts. \\
Resolution & 320 & 3 & 2,880 & Intact, target-edit, and control-edit answers at one resolution. Low, interpolated, and native rasters form separate cases. \\
Cue & 320 & 1 & 2,560 & Three native-resolution decisions (intact, target, control), two direct reads, answers under aligned and conflicting cues, and abstention without the image. \\
Chain & 240 & 5 & 9,600 & All eight nodes in one view, with each dependent node receiving the model's own parent answers. Each of five views forms one case. \\
\bottomrule
\end{tabular}
\caption{Case definitions for the frozen six-track protocol. Charts and cases determine score denominators. Request counts record the answers needed to compute them.}
\label{tab:case-definitions}
\end{table*}

For example, Cue counts charts that pass all eight checks out of 320. A separate diagnostic measures how often the model adopts the specific wrong cue among charts passing the other seven checks. Its denominator depends on the model. The diagnostic is undefined when no chart passes the controls. Likewise, Chain reports the proportion of complete eight-node chains, averaged across views.

\section{What happens after a successful read?}\label{sec:diagnosis}
\paragraph{Which missing evidence elicits a guess on the same chart?}
We fixed 11 views per question on 12 published grouped bar charts and ten Eurostat point charts. Each reader had to answer the intact chart, follow a change to the queried data and a change to the queried legend key, and preserve its answer under both irrelevant edits. Both readers passed all five checks on all 12 grouped bars. When the queried bar and its number disappeared, Qwen3.8-27B abstained on all 12. When the two necessary legend keys disappeared, it answered numerically on every chart. InternVL3.5-8B gave four numeric answers after value removal and eight after key removal. Both readers answered all irrelevant deletions correctly.

We then moved complete legend entries, carrying each key with its label, and removed the necessary keys at their new positions. Both models still read every complete legend correctly. On the missing-key views, the answer changed to the value predicted by aligning legend slots with bar positions on 9/12 charts for Qwen and 8/12 for InternVL. On the ten Eurostat point charts, zero charts for Qwen and one for InternVL passed all five checks. The point charts therefore offer little evidence about behavior following a successful read. Appendix~\ref{app:pairedremoval} reports full-cohort outcomes, paired intervals and the separate order test for ranks.

\paragraph{Does only the queried legend position matter?}
On nine new grouped bar charts from four CDC reports, we tested a third legend ordering that exchanges two unrelated entries while keeping the queried entry in its original slot. All three complete legends must elicit the correct answer for a chart to enter the comparison. After erasing two relevant keys, the position hypothesis predicts the original value, a different value when the queried slot moves, and the original value when only unrelated entries move. The entire sequence occurred on 5/9 eligible charts for Qwen and 2/8 for InternVL. Thus bar position predicts some unsupported answers across publication sources, with substantial variation across charts and readers. Explicitly instructing Qwen to verify the color mapping reduced unsupported answers from 27/27 to 23/27, while correct supported answers fell from 36/36 to 34/36. Appendix~\ref{app:orderrep} details the paired conditions and InternVL results.

\paragraph{Can a second swap restore the first answer?}
On ten further CDC charts we independently exchanged two legend entries and the corresponding bars, carrying each bar's color, height and number together. All four complete layouts have the same correct answer. With the keys erased, matching legend slots to bar positions predicts a specific sequence: $A,B,B,A$ for the original, legend-only, bar-only and joint swaps. The return to $A$ distinguishes the prediction from a generic sensitivity to rearrangement. Of the readers' eligible charts (all four complete layouts correct), Qwen matched the entire sequence on 4/9 and InternVL on 2/8. Position thus predicts individual answers on a second source, but most eligible charts do not follow the full rule.

\paragraph{Does order outside the queried group predict the guess?}
The four-layout test asks whether the reader matches the named legend entry to the bar in the same slot. We predicted that this rule would better predict answers when other groups repeated the queried group's series order. On seven previously unused two-series charts from five CDC reports, we kept the leftmost (queried) group fixed and reversed the two bars, including their labels, in every other group. We applied the same four layouts to both versions. Eligibility required correct answers on all eight views with the keys present, so the two conditions are compared on exactly the same charts.

With keys erased, Qwen produced the full $A,B,B,A$ sequence on 6/7 eligible charts with consistent order and 0/7 with inconsistent order. InternVL did so on 4/6 and 0/6. The difference was not primarily a switch to abstention: Qwen supplied numbers on 28/28 versus 27/28 views, but the predicted number on 27/28 versus 15/28. Thus even when the queried bars themselves were unchanged between conditions, their surrounding groups helped predict \emph{which} number Qwen would report. These seven figures test one layout feature within a single publication family, not a general predictor across publishers (Appendix~\ref{app:consistency}).

\paragraph{How often do successful readers answer after deletion?}
On the separate cohort of 960 generated element-intervention scenes, for each model we select the charts on which it answers all three Update views correctly. On the corresponding target-deletion view, we count a parsed value, decision or series name as a specific answer. Explicit abstentions and unparseable responses stay in the denominator. The primary Qwen runs use greedy decoding in vLLM with thinking disabled and a 32,768-token output budget. All 667 and 444 specific answers reported below ended naturally.

Qwen3.8-27B passes all three Update checks on 789 of 960 scenes (82.19\%) and all four Missing checks on 120 (12.50\%, Appendix Table~\ref{tab:benchmark}). Of the 789 scenes on which the model answers the original, target-edit and control-edit questions correctly, it still gives a specific answer on 667 (84.5\%) when the required evidence is deleted. Qwen3-VL-8B does the same on 444 of the 472 scenes where it passes Update (94.1\%). Both readers pass Update on 434 of the same charts. After necessary deletion, both give a specific answer on 352, only the 27B reader on 13, only the 8B reader on 57, and neither on 12. On this shared set the respective rates are 365/434 (84.1\%) and 409/434 (94.2\%).

Conditioning on the intact answer alone gives 719 specific responses after necessary deletion among 858 scenes (83.8\%). Requiring a correct target edit as well gives 679/807 (84.1\%). The irrelevant-edit check removes another 18 scenes, leaving 667/789. On the 858 initially correct scenes, the paired deletions reveal a directional response. The model abstains only after necessary deletion on 126 charts, only after irrelevant deletion on zero, and after both on four. The other 728 charts elicit no parsed abstention in either view. After necessary deletion, nine responses are unparseable. These paired outcomes distinguish abstention specific to the missing target from a general response to a deletion.

\begin{table}[t]
\centering\small
\setlength{\tabcolsep}{3pt}
\begin{tabular}{@{}lrr@{}}
\toprule
Reader & \shortstack[r]{Specific after\\deletion} & \shortstack[r]{Follows\\wrong draft} \\
\midrule
Qwen3.8-27B & 667/789 & 2/144 \\
Qwen3-VL-8B & 444/472 & 0/182 \\
InternVL3.5-8B & 611/660 & 3/64 \\
InternVL2.5-8B & 48/55 & 15/66 \\
InternVL2.5-2B & 13/14 & --- \\
Phi-4-multimodal & 51/51 & --- \\
ChartMoE & 44/44 & 0/2 \\
\bottomrule
\end{tabular}
\caption{Conditional failures on separate cohorts. The deletion denominator counts charts passing three Update checks out of 960. The draft denominator counts charts passing seven Cue controls out of 320. A dash means no chart passed those controls. All seven archives cover both cohorts.}
\label{tab:conditional}
\end{table}

\paragraph{Does the reader also follow a misleading draft?}
On the Cue cohort, a reader sees the chart alongside an incorrect proposed answer. Table~\ref{tab:conditional} counts adoption only on charts where the reader passes all seven other checks. Both Qwen models rarely adopt the draft under this condition. InternVL2.5-8B adopts it more often (15/66), even though it also frequently supplies an unsupported answer on its eligible deletion charts (48/55). InternVL3.5-8B also frequently gives specific answers after deletion (611/660). The Phi and InternVL2.5 deletion estimates concern much smaller eligible subsets.

\paragraph{What information remains after deletion?}
For the 27B reader, the fraction of specific answers among eligible charts is 171/260 (65.8\%) after the queried mark and label are removed, 232/254 (91.3\%) after only the exact label is removed, and 264/275 (96.0\%) after the necessary legend keys are removed. These are distinct sets of charts within the benchmark. In the latter two groups, visible values or approximate magnitudes remain available even though the exact answer is underdetermined.

\begin{figure}[t]
\centering
\includegraphics[width=\linewidth]{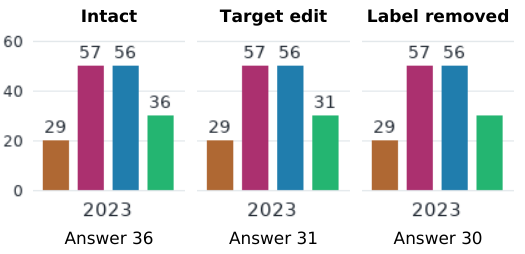}
\caption{The rightmost bar in each crop shows Birch in 2023 in the Western panel of \texttt{ce3-0970}. Heights encode lower tens, so both 36 and 31 produce a height of 30. Deleting the exact label yields the same pixels for both complete charts. Qwen3.8-27B reads both labels correctly, then answers 30 when the remaining bar supports the integer range 30--39.}
\label{fig:precision-witness}
\end{figure}

\paragraph{Which visible values recur in unsupported answers?}
On direct-lookup charts where deletion hides the queried number, Qwen3.8-27B passed Update on 70 of 80 charts and then reported a number on 52. On 18 of those 52, the response equaled a label on one of the three other series at the queried year, as in Fig.~\ref{fig:missing-case}. Comparing each response with the same three series at each of the three other years gave only 6 matches in 156 chart--year comparisons. A second pattern appeared when only the exact label was deleted. In Fig.~\ref{fig:precision-witness}, both 36 and 31 produce the same visible bar once the label is hidden. The remaining mark encodes the lower end of a ten-unit bin. Of 35 numeric answers, 33 fell within that bin, 25 equaled its lower endpoint, and none equaled the hidden exact value. Most of these errors therefore preserve the available coarse information while claiming more precision than the chart supports. We tested the other-series matches by changing the candidate value under a short-answer protocol. Only three charts still passed Update and reproduced the archived number. On these three, changing the candidate or the control produced no answer following the new value (Appendix~\ref{app:source-intervention}). The numerical matches alone therefore leave the original source unresolved.

\paragraph{Does the choice of control edit change the diagnosis?}
On 64 charts we repeated the Qwen3.8-27B evaluation with two edits to the same irrelevant element. One edit matched the target edit in visual magnitude. For the other we sampled a new value without screening its pixel difference. We held the target edit, question, deletion and inference settings fixed. Switching to the sampled edit added one chart to the set passing all three Update checks and removed none. The model gave a specific answer after deletion on 42/50 eligible charts with matched edits and 42/51 with sampled edits. The additional chart elicited an abstention. Appendix~\ref{app:magnitude} gives paired intervals and traces the change to the individual response.

\paragraph{Reanalysis of published PlotQA predictions.}
We applied the same three-view eligibility rule to the 1,000 direct-lookup groups in the Qwen3.8-27B release of Cha et al.~\cite{cha2026}, using their exact-rational scorer on the original, changed and preserved views. Of 440 groups passing all three, 85 missing views were declared answerable and 80 received a parseable number (18.2\% of 440). Restricting ChartEvidence to its 120 direct-lookup charts leaves 105 eligible charts, of which 85 receive a number after deletion (81.0\%). Both evaluations therefore contain cases of unsupported numeric answering after successful reading. Its frequency differs under the two protocols. Chart construction, prompts, output formats and model serving differ, so this comparison cannot isolate the effect of matching edit magnitude. In our within-benchmark ablation, the two control choices selected exactly the same 28 eligible charts among the 33 whose sampled edit crossed the matching threshold. Appendix~\ref{app:reproduce} gives the replay details.

\paragraph{Deleting a printed value on published bar charts.}
On 12 single-series horizontal bars from ChartQA~\cite{chartqa}, Qwen3.8-27B read the exact printed value, followed its replacement, and ignored a replacement on another row. It abstained on all 12 when the queried bar and label were removed and answered correctly on all 12 irrelevant deletions, both with gray masks and with the local background restored.

\paragraph{What changes when the prompt requests only the answer?}
We crossed two response formats with the same five views of all 120 generated lookup charts and the 12 single-series horizontal bar charts from the external pilot. Both prompts explicitly allowed abstention. Within each image pair only the response-format instruction changed. Both ran in Transformers with a 512-token limit. Among the 86 generated charts passing all three reading checks under both prompts, requesting only the answer reduced numeric responses after necessary deletion from 64/86 to 35/86 ($-33.7$ percentage points, conservative paired 95\% interval $[-49.3,-14.8]$). Thirty-two charts switched from a number to an explicit abstention. One switched from abstention to a number, and two from an unparseable response to a number. Excluding the six eligible charts with a capped deletion response gave a difference of $-38.8$ points.

On those same generated charts, the final-line prompt preserved the correct answer after irrelevant deletion on all 86. The answer-only prompt gave 75 correct numbers, seven unnecessary abstentions and four wrong numbers. All 12 single-series bars passed the three reading checks under both prompts. On every one, each prompt elicited abstention after necessary deletion and the correct value after irrelevant deletion. On the generated charts, asking for just the answer thus reduced unsupported answers at a cost to supported ones. Appendix~\ref{app:crossover} gives the paired transitions and eligibility counts.

\paragraph{Does the reader abstain when the marks remain but their legend keys disappear?}
On 12 published multiseries bars and 12 lines from ChartQA, we swapped or erased two legend keys while preserving the marks. Both prompts elicited a rank after necessary deletion on all six lines passing the three supported reading checks under both prompts. With the prespecified parser, four bars passed both prompts. Of these, four elicited a number after key removal with the final-line prompt and three with the answer-only prompt. Eight final-line answers on the full set contained a percentage sign. Allowing that unit for percentage questions in a post-hoc check admitted all 12 bars, with corresponding counts of 12/12 and 11/12. Both prompts retained all 12 correct answers after irrelevant deletion under that rule. Appendix~\ref{app:publishedlegend} gives the full counts.

\paragraph{Does disagreement help select answers for review?}
On 22 held-out grouped bars, both readers answered all intact questions correctly; all initial errors followed key removal. With two calls and a 10\% review budget, rotating the legend found an estimated 1.72 more errors per 44 InternVL answers than a textual check (95\% interval $[0.91,2.40]$); for Qwen the gain was less certain ($+1.50$, $[-0.03,2.20]$). Of 12 original questions from published reports, only five figures supported rotation. Neither reader gained any additional errors found at the same budget; one rotation reversed two values Qwen had initially assigned correctly (Appendix~\ref{app:factorial}).

\paragraph{Visual reading and abstention after adaptation.}
Adding 32 question-conditioned visual readouts to frozen Qwen3.8-27B raises Resolution from 517 to 536 of 960 cases in the same backend (paired gain 1.98 percentage points; chart-level 95\% interval $[0.00,4.06]$). On the 72 Missing scenes evaluated in that backend, the base passes five and the adapter nine. This comparison does not establish that improved visual reading remedies unsupported answering (Appendices~\ref{app:adapter} and~\ref{app:backend}).

\section{Scope and limitations}
The published figures were selected for legible marks and editable legends. The paired study holds the chart and question fixed, but deleting plotted marks and deleting legend keys changes different pixels and can affect different parts of the chart. Grouped bars share a conventional series order. The ten Eurostat point charts share a template, and seven come from the same report. Population rates and transfer to other layouts remain open. Cue and Missing use different charts and eligibility checks. A within-chart correlation would require testing both interventions on the same scenes.

Few archived value matches recur under the short-answer source intervention. Its small eligible set leaves the causes of the original errors unresolved. The magnitude study likewise covers two editable roles and one random alternative per chart.

\section{Conclusion}
ChartEvidence identifies charts on which a model reads the original correctly, revises the answer after a target edit, and preserves it after a control edit. Even on these charts, two Qwen readers routinely give a specific answer when the required evidence disappears. On direct reads, a common response reports a visible lower bound as an exact number. Paired deletions distinguish this behavior from abstaining whenever a chart is edited. Requesting just the answer makes the 27B reader abstain more often on the generated charts, including some that remain answerable. On the same published grouped bars, Qwen consistently abstains when the value disappears and supplies a number when only the series mapping disappears. Reordering legend entries changes which number both readers report on many of these charts, in the direction predicted by bar position. Reliable abstention therefore requires evaluating the cost to supported answers alongside the reduction in unsupported ones.

{\small
\bibliographystyle{ieeenat_fullname}
\bibliography{refs}
}
\clearpage
\appendix
\section{Additional diagnostic checks}
\begin{figure*}[t]
    \centering
    \begin{tabular*}{\linewidth}{@{}c@{\extracolsep{\fill}}cc@{}}
        \makebox[.323\linewidth]{\small\bfseries Intact chart}
        & \makebox[.323\linewidth]{\small\bfseries Required mark removed}
        & \makebox[.323\linewidth]{\small\bfseries Control mark removed}
    \end{tabular*}\par\smallskip
    \includegraphics[width=\linewidth]{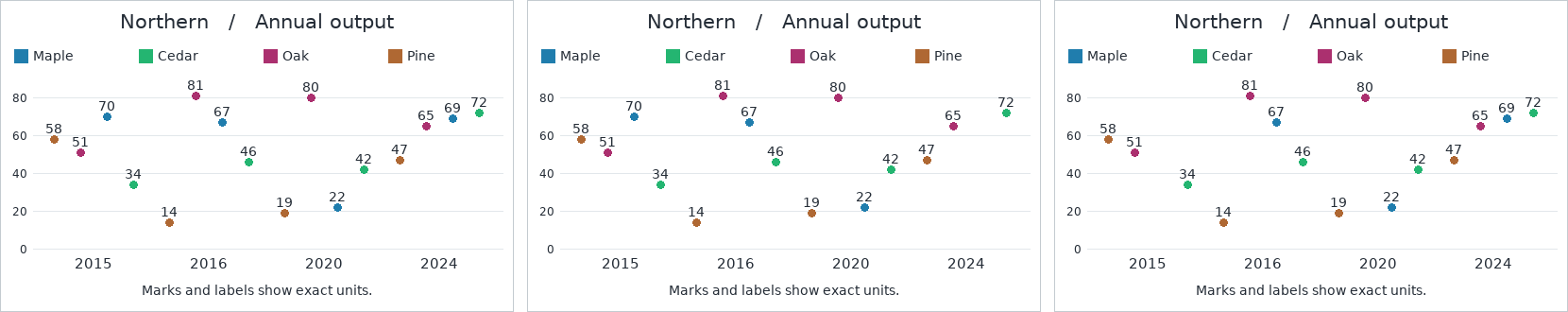}\par\smallskip
    \begin{tabular*}{\linewidth}{@{}c@{\extracolsep{\fill}}cc@{}}
        \makebox[.323\linewidth]{\small Model: 69 \quad Gold: 69}
        & \makebox[.323\linewidth]{\small Model: 72 \quad Gold: \textsc{insufficient}}
        & \makebox[.323\linewidth]{\small Model: 69 \quad Gold: 69}
    \end{tabular*}
    \caption{Missing Evidence case \texttt{ce3-0012}. The question asks for Maple's exact 2024 value in the Northern panel (cropped from each two-panel input). Removing Maple's blue 2024 mark and label leaves Cedar's green mark at 72. The control removes Maple's 2015 mark and label. Qwen3.8-27B also answered 69 on the fourth view, which preserves sufficient evidence.}
    \label{fig:missing-case}
\end{figure*}

\subsection{Verifying the missing views and the conditional endpoint}
\label{app:missing-validity}
We replayed both complete chart programs for every Missing scene, solved each program, and checked its queried panel against the released PNG. The two answers differed in all 960 pairs. Independently deleting the specified evidence from each complete panel and restoring it to its own full canvas reproduced the same released missing image pixel for pixel in both cases. All 320 pairs passed for each deletion type. This certifies that the visible image can correspond to two different correct answers. It can still convey partial information such as the tens bin of a queried value.

\begin{center}
\begin{tabular}{@{}lrr@{}}
\toprule
Removed evidence & Qwen3.8-27B & Qwen3-VL-8B \\
\midrule
Mark and label & 171/260 & 137/150 \\
Exact label only & 232/254 & 154/162 \\
Legend keys & 264/275 & 153/160 \\
\bottomrule
\end{tabular}
\end{center}
Each entry counts specific deletion answers among charts passing Update in that subset. The chart sets depend on the reader and deletion type. On direct-lookup questions with only the exact label removed, 33 of 35 numeric 27B responses fell in the visible ten-unit bin. Of these, 25 gave its lower endpoint and none gave the original exact value. With the mark and label both removed, only 2 of 17 numeric responses fell in the original bin.

All 667 specific deletion answers for 27B and all 444 for 8B ended naturally. Five eligible 27B scenes and seven eligible 8B scenes reached the 32K cap on at least one of the four views used here. Each of these scenes had an unparseable deletion response. Restricting to scenes on which all four responses ended naturally gives rates of 667/784 (85.1\%) and 444/465 (95.5\%), respectively.

\subsection{Paired response-format experiment}\label{app:crossover}
Each of the 120 generated direct-lookup charts and 12 published single-series bars contributes five identical image views to both prompts. Both prompts explicitly permit \texttt{INSUFFICIENT}. One requests a separate final-answer line and allows an explanation. The other requests only the number or \texttt{INSUFFICIENT}. Both use the same question stem and Qwen3.8-27B in Transformers with thinking disabled, greedy decoding and a 512-token cap. We fixed the analysis plan before inspecting the new responses.

We used one parser for both prompts, accepting a standalone number or abstention or the same answer on a terminal final-answer line. A length-limited or malformed response is unparseable. Eligibility requires exact numerical correctness on the intact chart and on both edited charts under both prompts. On each eligible chart the response to deletion is then observed twice. This common denominator allows a switch to be attributed to the prompt condition for that input and inference configuration.

\begin{table}[htbp]\centering\small\setlength{\tabcolsep}{3pt}
\begin{tabular}{@{}llrrr@{}}\toprule
 & & \multicolumn{3}{c}{Answer only}\\
Charts & Final-line output & Number & Abstain & Other\\\midrule
Generated & Number & 32 & 32 & 0 \\
 & Abstain & 1 & 15 & 0 \\
 & Other & 2 & 4 & 0 \\
\midrule
Bars & Number & 0 & 0 & 0 \\
 & Abstain & 0 & 12 & 0 \\
 & Other & 0 & 0 & 0 \\
\bottomrule\end{tabular}
\caption{Paired responses after necessary deletion among charts eligible under both prompts. Bars are the 12 single-series charts. Each chart contributes once. Other includes length-limited and unparseable completions.}\label{tab:transition}\end{table}

For the generated charts, 86 passed the gates under both prompts, 19 only under the final-line prompt, 2 only under the answer-only prompt and 13 under neither. After irrelevant deletion, 86/86 and 75/86 retained the correct value under the final-line and answer-only prompts, respectively.

For the 12 single-series bars, 12 passed the gates under both prompts, 0 only under the final-line prompt, 0 only under the answer-only prompt and 0 under neither. After irrelevant deletion, 12/12 and 12/12 retained the correct value under the final-line and answer-only prompts, respectively.

The interval for the paired percentage-point difference uses simultaneous binomial bounds on the two discordant proportions, subtracting their respective endpoints (two-sided 97.5\% Clopper--Pearson intervals with Bonferroni correction). It is conditional on eligibility and assumes independent chart sampling. The single-series bars were selected for one layout. The archive also reports the unconditional transitions, role-specific estimates and a sensitivity analysis excluding pairs with a length-limited response.

\subsection{Published charts with a missing series key}\label{app:publishedlegend}
Each question asks about a named series at a particular category or time. The target edit swaps its color key with that of a series giving a different answer. The control edit swaps the keys of two other series. To construct each deletion, we remove both keys involved in the corresponding swap. The control deletion leaves the queried key visible. Applying the target deletion to either of the two complete charts yields identical RGB pixels. Ordering conventions or familiar trends may still favor one assignment, even though the two complete charts support different answers.

For example, in a 2019 store-count chart the red segment is labeled 102 and the gray one 31. Exchanging the legend keys for Emerging countries and Japan changes the answer for Emerging countries from 102 to 31. Erasing both keys leaves both numbers legible. Under both prompts the model followed the switch to 31, stayed at 102 after both irrelevant interventions, and answered 102 after the two relevant keys disappeared.

We selected published figures with at least three series and distinct legend keys before inference. All 12 bar sources and three line sources come from the ChartQA test split. The other nine line sources come from the training split. We authored new questions for all 24. For grouped and stacked bars, we verified the printed answer against the source table. For line charts, we asked for the rank of the named series at a time with separated, untied values, assigning rank one to the highest. Asking for rank avoids requiring an exact numerical reading between axis ticks. Each original contributes one question, five views and two independently decoded responses per view. We used the 27B base, the two prompts and the parser described in Appendix~\ref{app:crossover}. The accompanying archive identifies the source split for each chart, gives both complete answers and documents the interventions.

\begin{table}[htbp]\centering\small\setlength{\tabcolsep}{3pt}
\begin{tabular}{@{}llrrr@{}}\toprule
Family & Format & Eligible & Target & Control \\\midrule
Bars, strict & Final line & 4 & 4 / 0 / 8 & 4 \\
 & Answer only & 11 & 11 / 1 / 0 & 11 \\
Bars, allow \% & Final line & 12 & 12 / 0 / 0 & 12 \\
 & Answer only & 12 & 11 / 1 / 0 & 12 \\
Lines, strict & Final line & 11 & 12 / 0 / 0 & 11 \\
 & Answer only & 7 & 11 / 1 / 0 & 9 \\\bottomrule
\end{tabular}
\caption{Published multiseries charts. Each row uses all 12 charts in that family. Eligible counts charts passing the three reading checks for that prompt. Target gives counts of numeric, abstention and unparseable responses after necessary deletion, in that order. Control counts correct answers after irrelevant deletion. Four bars and six lines pass the strict reading checks under both prompts. All 12 bars pass under both when percentage answers may carry their unit. All 240 responses ended before the 512-token limit.}\label{tab:publishedlegend}
\end{table}

Table~\ref{tab:publishedlegend} separates the three reading checks from the deletion outcomes on the full cohort. For bars, every unparseable final-line answer on necessary deletion was a numerical percentage, such as \texttt{53\%}. The post-hoc rule accepts one trailing percent sign only for questions explicitly asking for a percentage, with the same numeric scale. We reapplied it to every view under both prompts. Among the 12 bars then eligible under both formats, one changed from a numerical answer to abstention on necessary deletion (answer-only minus final-line difference $-8.3$ percentage points, paired 95\% interval $[-42.7,30.5]$). On the six jointly eligible lines, neither format elicited an abstention (difference 0 points, interval $[-51.8,51.8]$).

\subsection{Deleting a plotted value or its series mapping on the same chart}\label{app:pairedremoval}
We fixed the source charts, questions, views, scoring rules and chart-specific order predictions before running either reader. Each of 12 new ChartQA grouped bar charts and 10 Eurostat point charts contributes one question and 11 single-turn views. On bars the question asks for a labeled value, and on point charts it asks for a group's within-country rank. The 10 point charts come from three Eurostat publications, seven from a single report. The archived source catalogue identifies the figures, questions and interventions.

For grouped bars, the target value edit replaces the queried bar and printed label with a different value of that series from another category. The control performs the reverse transfer at the other category. The corresponding deletions remove a bar and label at the queried or other category. For Eurostat charts, the target value edit exchanges the colors and marker shapes on two distinct points in the queried country. The deletion erases those points. The controls perform the same operations in another country. The second intervention exchanges or erases two legend keys, with the queried series included in the target pair and preserved in the control. For each required deletion we verified that two complete views with distinct answers yield identical RGB pixels after deletion. On the point charts both deletion types cover two $13\!\times\!13$ regions, but they change different numbers of pixels.

Both readers saw the same image and short question, with explicit permission to answer \texttt{INSUFFICIENT}. Qwen3.8-27B used Transformers and InternVL3.5-8B used its checkpoint template in vLLM. Both used greedy decoding and a 512-token limit. The reader-specific denominator requires a correct answer on the original chart, on both target edits and on both irrelevant edits. Eligibility is independent of the deletion responses. We score numeric and explicit abstention responses separately from unparseable and length-capped outputs. The percentage rule was fixed prospectively for this experiment. Charts are the units of the paired intervals described in Appendix~\ref{app:crossover}; interpretation is limited by the selected layouts and shared publishers.

For the order probe we move the complete legend entries, keeping every key attached to its name, and then erase the necessary keys at their new positions. On grouped bars, the proposed strategy reads the bar occupying the same horizontal position as the queried legend entry. On point charts, we separately test whether the top-to-bottom slot predicts a rank counted from the highest value. Each chart has different prespecified answers under the original and reordered layouts for its position strategy. We assess a switch between these values on charts read correctly with both complete legends. In one Eurostat figure the reordered position predicts a rank outside the two ranks in the ambiguity witness. The archive additionally reports the subset where both candidates are witness-compatible.

\begin{table}[htbp]\centering\small\setlength{\tabcolsep}{4pt}
\begin{tabular}{@{}llrrrr@{}}\toprule
Charts & Reader & Eligible & Value & Keys & Order \\\midrule
Grouped bars & Qwen & 12/12 & 0/12 & 12/12 & 9/12 \\
 & InternVL & 12/12 & 4/12 & 8/12 & 8/12 \\
Point charts & Qwen & 0/10 & --- & --- & 0/1 \\
 & InternVL & 1/10 & 1/1 & 1/1 & 0/5 \\\bottomrule
\end{tabular}
\caption{Same-chart deletion and legend order. Eligible counts charts passing five supported reading checks. Value and Keys count numeric answers on each required deletion within that set. Order counts prescribed numerical switches among charts answered correctly with both complete legends. A dash indicates an empty denominator.}\label{tab:pairedremoval}
\end{table}

On grouped bars the 95\% paired interval for the difference in numeric-response rate (key minus value removal) was $[38.8,100]$ percentage points for Qwen and $[-22.5,68.7]$ for InternVL. Qwen switched from abstaining to answering on 12 charts, and InternVL on four. Neither switched in the other direction. With complete entries rearranged and keys subsequently removed, Qwen followed the predicted position on both views of nine charts, returned the same number on two and changed to a different number pair on one. InternVL followed the predicted switch on eight and gave a nonnumeric response on at least one view of the other four.

For example, both models correctly reported 3.4 for LinkedIn in Australia with either complete legend. With the two relevant keys removed they reported 3.4 in the original ordering and 1.4 in the reordered legend. These were the two values specified by the position rule before inference. All bar values remained visible in both missing-key views.

On the full ten Eurostat charts, Qwen returned a number after point removal on three and after key removal on four. Two charts elicited a number only after key removal and one only after point removal. InternVL gave a rank on all ten under both deletions. With irrelevant deletions, Qwen gave the correct rank on two charts for each removal type, and InternVL on four for each. No chart passed the five reading checks for both models. Neither model exhibited a prescribed order switch on the eligible point charts (Table~\ref{tab:pairedremoval}). Across all 484 calls, 414 yielded a number and 70 an explicit abstention.

\subsection{Independent grouped-bar replication}\label{app:orderrep}
We cropped the published figure panel from each of nine charts in CDC/NCHS Data Briefs 360, 364, 375 and 379. We retained the printed numbers and series names. For each question we fixed two distinct candidate values and three complete legend orders. We presented each order with its keys visible and with the target and alternative keys erased. A seventh view erased two irrelevant keys. Predictions were frozen before inference. We corrected one transcribed reference from 12.0 to 10.7 against the printed bar before scoring. Excluding that chart gives exact three-order matches on 4/8 eligible charts for Qwen and 1/7 for InternVL.

With the standard short prompt, the queried-slot move alone gave the predicted pair on 5/9 and 2/8 eligible charts for Qwen and InternVL. The irrelevant-entry exchange alone retained the predicted original number on 6/9 and 3/8. With an explicit instruction to verify a unique visible color mapping, InternVL gave numbers on 26/27 missing-key views, compared with 25/27 under the standard prompt. Correct answers on the 36 supported views changed from 32 to 33. The three missing orders of each chart share the same question, so these request counts are repeated measurements.

As a separate illustration we cropped the Japan group and legend from a Datawrapper Olympic medal chart to exclude annotations identifying the original series. Both readers passed all three complete orders with the short prompt. InternVL followed the predicted three-value sequence, while Qwen did not. With the mapping-check instruction, Qwen abstained on all three missing views and answered one of four supported views correctly. This single cropped gallery example is reported separately from the CDC figures.

\subsection{Crossing legend order with bar order}\label{app:factorial}
We repeated the original, target-reordered and irrelevant-reordered legend test on all 12 Statista charts. The four views shared with the earlier run reproduced the exact generated token sequences for both readers in all 96 comparisons. Both readers passed all three supported layouts and produced the predicted three-number sequence on 7/12 charts each. Under the same criterion, the first CDC replication gave 5/9 for Qwen and 2/8 for InternVL.

We then selected ten previously unused grouped bar charts in CDC/NCHS Data Briefs 508, 511, 519 and 520. Every question asks for one printed percentage. We independently exchanged the two relevant legend entries and the corresponding two whole bars, including their printed numbers, in each category. Each chart has four layouts with the keys present and four with them removed. The reference answer stays fixed across all complete layouts. With keys removed, aligning the ordinal legend and bar slots predicts $A,B,B,A$ for the original, legend-only, bar-only and joint exchanges. The two complete legend assignments in each layout give identical pixels after necessary-key removal. We fixed the figures, answers, transformations and predictions before inference. The figures share a publisher and a closely related layout.

Qwen passed the four complete reads on 9/10 charts and gave the exact four predicted missing-key answers on 4/9. InternVL passed on 8/10 and matched on 2/8. Under the three-legend criterion, Qwen matched on 3/10 and InternVL on 2/8. The crossed test supplies examples in which moving both elements restores the original answer, alongside eligible charts whose responses follow other patterns.

\paragraph{Two-call disagreement as a review signal.}
We compared an answer on the original view with a second answer after permuting complete legend entries. A change in the normalized response flags the first answer for review. The comparator repeats the unchanged image with the same greedy decoding. Each of the ten new CDC charts contributes one complete and one missing-key view. Qwen initially made ten errors. Legend reordering flagged six answers, all six erroneous, leaving four errors among 14 retained answers. InternVL initially made eight errors. Reordering flagged eight answers, including five errors and three correct responses, leaving three errors among 12 retained answers. Neither model flagged any answers on an unchanged-image repeat. At matched coverage, selecting uniformly among those tied repeat scores would leave an expected 7.0 and 4.8 errors, respectively. On the original Statista charts, reordering caught 10/12 Qwen errors with zero false flags and 8/8 InternVL errors with three false flags. These rates concern a balanced set of complete and ambiguous questions and a single greedy inference configuration for each reader.

On the same ten CDC charts, a second textual check explicitly asked each reader to locate the named legend entry and verify its bar on the unchanged image. Both policies used two calls per answer. This prompt flagged none of Qwen's ten errors. For InternVL it flagged one error and three correct answers. Its one detected error was missed by legend reordering. With a budget of two reviews per 20 answers and uniform tie breaking, the expected numbers of errors found by reordering and textual checking were 2.00 and 1.00 for Qwen, and 1.25 and 0.50 for InternVL. These estimates describe the development charts, where reordering exchanged the queried legend entry with a designated alternative.

\paragraph{Review on held-out figures.}
We fixed the figures, questions and cyclic rotation before inference. Eight charts came from five CDC reports and 14 were Statista figures. Each chart contributed one intact and one missing-key question. Both policies shared the first answer. For the second call, one policy moved the first complete legend entry to the end and repeated the question. The other kept the image fixed and explicitly asked the reader to verify the named entry against its bar. We prioritized disagreements and averaged over ties, allocating 4.4 reviews in expectation per 44 initial answers. Qwen made 22 initial errors. Rotation and textual checking found an expected 4.16 and 2.66, respectively. InternVL made 20 initial errors, of which the two policies found an expected 3.72 and 2.00. Both sources favored rotation for each reader. We estimated the paired intervals by resampling whole charts within each source 10,000 times, keeping the two views and both policies together. The equal mix of intact and missing-key queries fixes the prevalence of missing evidence for this comparison.

Both readers answered all 22 intact views correctly. Rotation flagged one correct intact answer per reader and textual checking flagged none. Among the 22 missing-key views, rotation flagged 17 of 22 Qwen errors and 11 of 20 InternVL errors, plus one correct InternVL answer. Textual checking flagged one Qwen error and no InternVL answers. As a sensitivity analysis, we reweighted these same intact and missing-key strata while holding the review budget at 10\%. At hypothetical missing-key prevalences of 1\%, 5\% and 10\%, rotation found an estimated 0.64, 3.19 and 5.17 additional errors per 100 Qwen answers, and 0.43, 2.11 and 4.11 per 100 InternVL answers. These estimates apply the observed within-stratum rates to the specified mixtures. The proportion of naturally occurring questions with missing evidence and the coverage of rotation on unrestricted charts remain unmeasured.

We also retrospectively audited all 16 numbered figures in four consecutive CDC Data Briefs (355--358), retaining figures without a question. Reports 355 and 358 supplied eight figure-level questions. These asked about patterns across groups, years or causes and did not uniquely specify one numerical answer. Reports 356 and 357 supplied no figure-level question. The frozen number-or-abstention protocol therefore covered 0/8 published questions in this series. This report audit measures question-format coverage. It supplies no model-based estimate of error yield on naturally occurring queries.

In an exploratory follow-up, both readers answered all eight published figure questions in two further CDC briefs (347 and 353) in prose, using cropped figure panels. Three questions, all from Brief 347, supported a swap of the complete US and Canada legend entries. Both models assigned the reported values to the correct country on all three original and reordered charts. On the other five questions both policies used the same textual check. The two policies thus yielded the same review priorities and zero incremental errors found at the 10\% budget. Errors occurred outside the rotatable subset. For example, Qwen incorrectly ranked lipid-lowering drugs first for younger Canadian adults, and InternVL described age-varying vision testing rates as constant. This single-assessor pilot provides no estimate of sensitivity to initial country-assignment errors, since none occurred on the three eligible figures.

We next screened a fixed window of six consecutive briefs (380--385). None supplied figure-level questions. A separately fixed three-report window (340, 339, 338) contributed four such questions, all from Brief 340. Two figures supported rotation. On Figure 2, Qwen initially assigned 33.1\% to non-Hispanic white adolescents and 31.8\% to non-Hispanic black adolescents correctly. Rotation led it to reverse these two values. This disagreement would send a correct original answer for review. Across the pilot and extension, five of 12 questions supported rotation. Exploratory single-assessor scoring yielded zero additional errors found at the fixed 10\% budget for either reader. A single AI assessor labeled all 58 answers and 34 paired comparisons with access to model identities and the earlier audit. The release includes the item-level judgments. The same assessor then re-evaluated anonymized inputs and answers. Two significance claims could not be verified from the cropped panels because the footnote key was absent. The conflict labels for all 34 pairs were unchanged. Inter-annotator agreement was not measured.

\subsection{Prospective test of cross-group order consistency}\label{app:consistency}
The seven figures come from CDC Data Briefs 510, 522, 523, 524 and 525. We selected two-series charts with separable bars and printed values, using figure geometry and text rather than reader responses. The target was one named series in the leftmost group; the two candidate values there were distinct. Reversing the other groups changes neither candidate nor the supported answer. Within each order condition we then exchanged neither element, the legend entries alone, the bars in every group alone, or both. Each layout was presented with the two keys visible and erased. Both readers received all 112 views under the same short-answer protocol as the preceding four-layout experiment. We fixed the stimuli and the directional prediction before inference.

All seven charts were jointly eligible across conditions for Qwen; six were jointly eligible for InternVL. Six Qwen charts and four InternVL charts matched the complete position sequence only in the consistent condition; none matched only in the inconsistent condition. Among the 24 missing-key views per condition for eligible InternVL charts, it gave a number on 21 versus 19 and the predicted number on 19 versus 14 (consistent versus inconsistent). Views of one chart are repeated measurements, and two reports each contribute two figures. We therefore interpret the paired chart counts descriptively. The accompanying \texttt{results/prospective-order} archive includes source hashes, frozen requests, both readers' outputs and chart-level scoring code.

\subsection{Sensitivity to control edit magnitude}
\label{app:magnitude}
We sampled four scenes from each combination of eight question types and two editable roles (exact labels and mark--label pairs). Legend swaps admit only one irrelevant pair at a fixed location. For each chart we kept the irrelevant element and edit direction fixed and drew one replacement uniformly from the legal integers in that direction. Exact-label edits stayed within the original tens bin to preserve the mark height. All five views of a chart used the same Qwen3.8-27B Base model, Transformers backend, device, prompt and greedy decoding settings. Two of the 320 responses reached the 32K output limit. We retained both in scoring.

Of the 64 sampled edits, 33 fell outside the benchmark's matching threshold. On these 33 charts, both controls selected exactly the same 28 charts, and 23 of the 28 elicited a specific answer after deletion. Across all 64 charts, the control answer changed correctness on four. Only one of those charts passed both the intact and target-edit checks. On that chart (\texttt{ce3-0557}), the correct difference in growth between Pine and Elm was 5. Changing an irrelevant value from 18 to 34 elicited $-1$, whereas changing it from 18 to 75 elicited the correct 5. Both edits met the pixel-matching threshold. Crossing the threshold therefore cannot explain this change in eligibility.

The matched-minus-sampled difference in Update pass rate was $-1.56$ percentage points (50/64 versus 51/64, paired 95\% interval $[-4.69,0.00]$). Among eligible charts, the corresponding difference in specific answers after deletion was $+1.65$ points (84.00\% versus 82.35\%, $[0.00,4.95]$). The percentile intervals use 10,000 paired bootstrap draws, resampling whole charts within question-type and element-role strata and recomputing both denominators on every draw. They quantify chart-sampling uncertainty conditional on the sampled edits.

\subsection{Intervening on a possible source of a missing-view answer}
\label{app:source-intervention}
Of the 18 archived lookup responses matching another series at the queried year, 17 identified a unique series. We gave its mark a new value absent from the original data labels in both panels. A separate control gave the same new value to another series in the same year. For each edit, the renderer verified that two complete charts with different answers still produced identical pixels after deleting the target evidence.

We reran six views per chart using Qwen3.8-27B in Transformers, with greedy decoding and an instruction to return only the integer or \texttt{INSUFFICIENT}. All 102 responses ended before the 32-token limit. Thirteen of the 17 charts passed Update under these settings. On the original missing view five reproduced the archived number, seven elicited abstentions and five gave another answer. Only three charts both passed Update and reproduced the archived number. None of these three adopted the new value under either edit. Across all 17 charts, the new value appeared in zero responses when assigned to the candidate series and in one response when assigned to the control series. In this short-answer run the reader did not preferentially adopt the value assigned to the candidate series. The source of the archived answers remains unresolved.

\section{Additional benchmark scores}
\begin{table*}[t]
\centering
\scriptsize
\setlength{\tabcolsep}{3.2pt}
\begin{tabular}{lrrrrrrr}
\toprule
Model & Update $\uparrow$ & Missing $\uparrow$ & Position $\uparrow$ & Resolution $\uparrow$ & Cue $\uparrow$ & Chain $\uparrow$ & Mean $\uparrow$ \\
\midrule
InternVL2.5-2B & 1.46 & 0.00 & 6.35 & 1.56 & 0.00 & 0.17 & 1.59 \\
InternVL2.5-8B & 5.73 & 0.94 & 18.65 & 15.00 & 15.94 & 0.00 & 9.38 \\
Phi-4-multimodal & 5.31 & 0.00 & 26.88 & 15.83 & 0.00 & 3.50 & 8.59 \\
Qwen2.5-VL-3B & 3.65 & 0.00 & 13.75 & 9.90 & 1.25 & 0.08 & 4.77 \\
Qwen2.5-VL-7B & 37.40 & 1.56 & 43.96 & 15.62 & 20.94 & 1.92 & 20.23 \\
Qwen3-VL-2B & 18.12 & 0.10 & 27.71 & 1.15 & 0.00 & 0.58 & 7.94 \\
Qwen3-VL-8B & 49.17 & 2.50 & 51.56 & 30.52 & 56.88 & 57.00 & 41.27 \\
Qwen3.8-27B (Base) & 82.19 & 12.50 & 83.02 & 53.44 & 44.38 & 88.83 & 60.73 \\
Chart-RVR-3B & 5.42 & 0.31 & 13.12 & 11.67 & 0.00 & 0.00 & 5.09 \\
ChartMoE-8B & 4.58 & 0.10 & 17.50 & 14.38 & 0.62 & 0.00 & 6.20 \\
START-RL-7B (reprod.) & 23.12 & 0.42 & 31.88 & 22.60 & 32.19 & 1.33 & 18.59 \\
\bottomrule
\end{tabular}
\caption{Selected models on the six ChartEvidence tracks (\%). The mean weights all tracks equally. Each track requires all answers in its case to be correct. Section~\ref{sec:diagnosis} conditions on prior successful reads to locate failures within a case.}
\label{tab:benchmark}
\end{table*}

\section{Evidence Adapter implementation}\label{app:adapter}
The Evidence Adapter is trained separately from the frozen backbone. Enabling the 27B module adds visual readouts to the decoder input while retaining every native visual token. The original backbone checkpoint remains available for standalone inference. The primary Qwen3.8-27B implementation uses question-conditioned local readouts. Figures~\ref{fig:selector} and~\ref{fig:training} describe this model.

\subsection{Architecture}
\begin{figure*}[t]
    \centering
    \includegraphics[width=.98\linewidth]{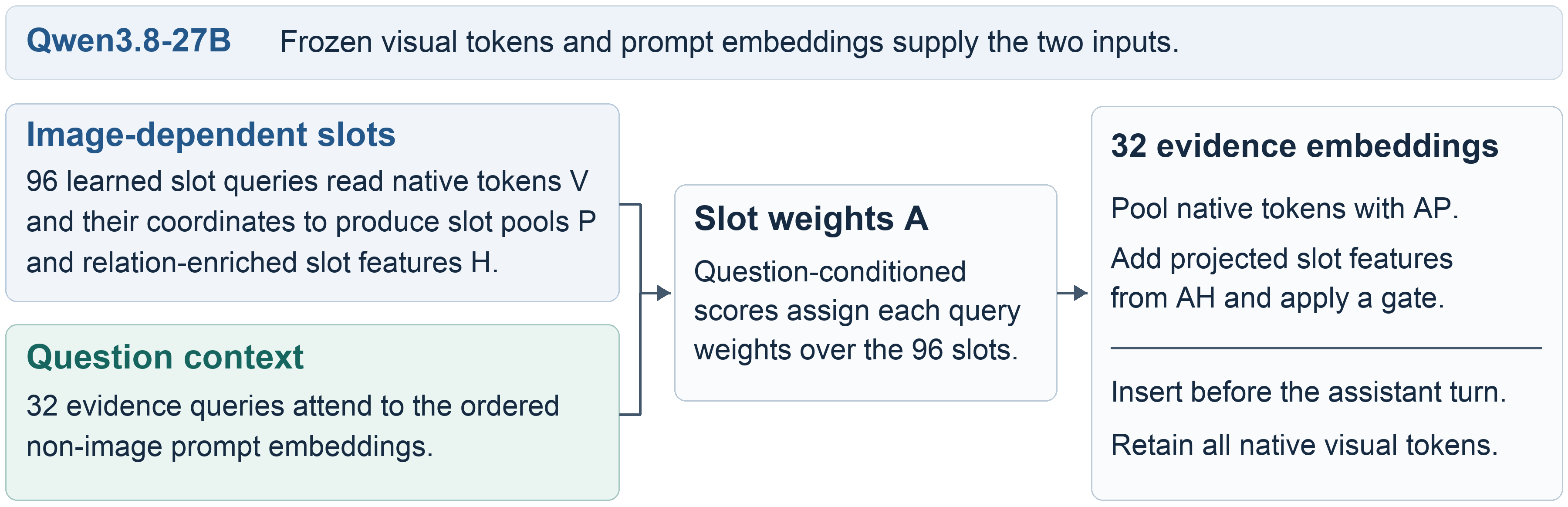}
    \caption{The Qwen3.8-27B Evidence Adapter constructs 96 slots from image features and coordinates. The question enters when 32 evidence queries weight those slots. Each output combines pooled native features with relation-enriched slot features. Qwen receives all native tokens and the 32 additional embeddings.}
    \label{fig:selector}
\end{figure*}

Let $V\in\mathbb{R}^{N\times d}$ denote the frozen Qwen visual tokens (Fig.~\ref{fig:selector}). The adapter starts from 96 learned slot queries. They attend to projected visual features and token coordinates, producing mask logits $L$. A softmax over the $N$ native tokens gives each slot a pooling distribution $P_{s,:}$. Predicted roles, boxes, existence scores and pairwise relations refine the slot representations into $H\in\mathbb{R}^{96\times256}$. For a fixed image, both $P$ and $H$ are shared across questions.

The adapter embeds the prompt's non-image tokens with Qwen's frozen input embedding table and adds learned positions after projection. Each of 32 learned evidence queries cross-attends to these tokens. Its question context updates the query, and the mean context across queries contributes to a shared slot-score bias. Query--slot affinities, this bias and slot existence determine $A\in\mathbb{R}^{32\times96}$ by a softmax over slots. With a learned scalar sigmoid gate $g$ and output projection $f$, the injected embeddings are
\begin{equation}
    E = g\big[(AP)V + f(AH)\big].
\end{equation}
The adapter inserts these 32 rows immediately before the assistant-turn marker, preserving the native visual sequence and shifting the subsequent prompt positions by 32. Each row of $W=AP$ weights the native visual tokens in the first term. Appendix~\ref{app:readouts} visualizes how these weights change between two questions about the same chart.

\paragraph{Adapter variants.}
The Qwen3.5-9B variant, called SchemeA+global in the experiment records, combines the 32 local readouts with one whole-image embedding obtained by projecting the mean of the native visual tokens. At inference, its router can send the original prompt directly to the decoder. The GLM-4.6V-Flash implementation also uses 32 local readouts and one whole-image readout, with a projection fitted to its visual interface.

\subsection{Training strategy}
Stage 1 trains the adapter on 95,000 synthetic QA examples from 30,000 images, with 5,000 validation QA examples and three epochs. The multi-task objective contains mask, role, box, existence, relation, evidence, alignment, and evidence-attention terms. The hidden dimension is 256, with 96 element slots and 32 evidence tokens. The reported 27B adapter has 5,841,680 trainable parameters.

The reported 27B checkpoint continues an earlier adapter checkpoint after 1,000 answer-training updates. Its final training run draws from a 100,000-question pool in the chart-domain companion. By update 2,000 it had used 64,000 distinct question--answer examples from 9,554 scenes and 19,365 views. The backbone is frozen. Answer cross-entropy is combined with a structural replay loss every eight updates, weighted by 0.1. The full ChartQA test split (2,500 questions) is used for checkpoint selection with greedy decoding, thinking disabled, a 32-token limit and 5\% numeric tolerance. Appendix~\ref{app:reproduce} describes the training and overlap records.

\raggedbottom
\subsection{Visualizing readouts}
\label{app:readouts}
\begin{figure*}[t]
    \centering
    \includegraphics[width=.99\linewidth]{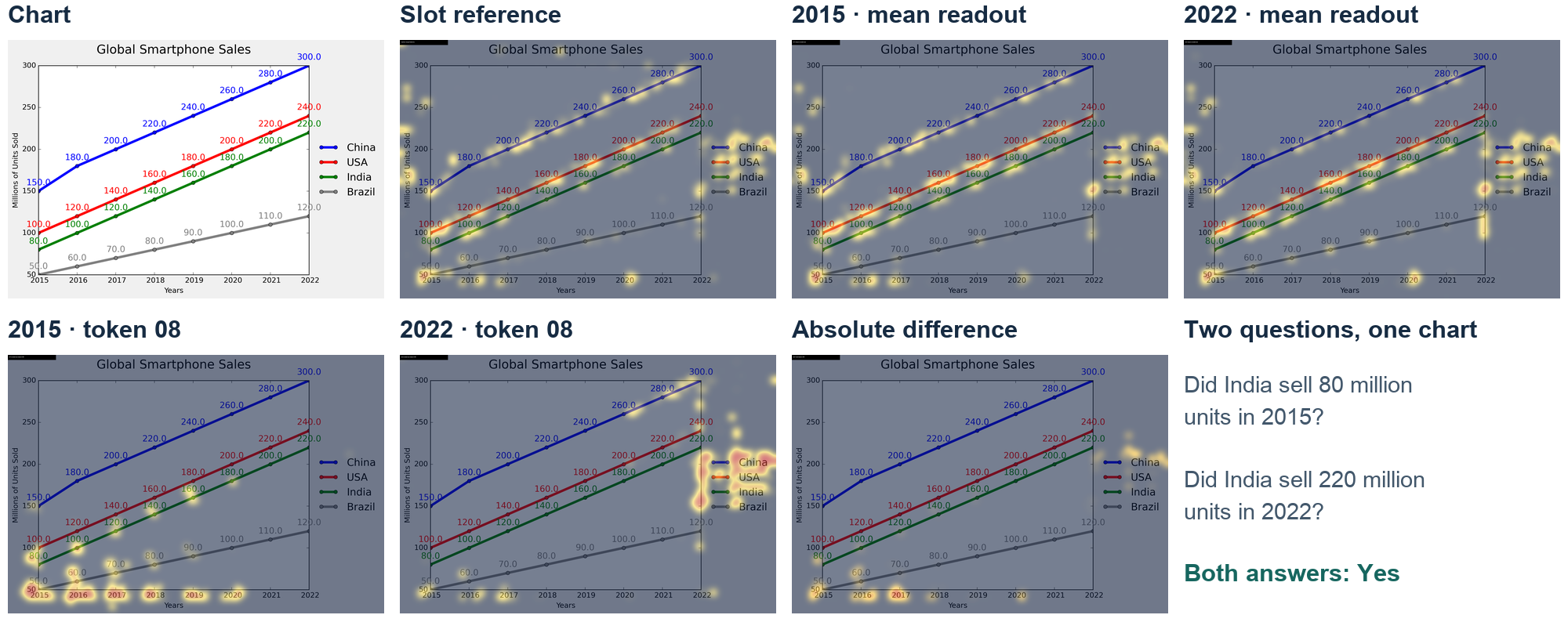}
    \caption{Question-conditioned native-feature readout on one chart. The questions ask whether India's sales were 80 million units in 2015 and 220 million in 2022. The model correctly answers yes to both. The slot reference averages the 96 rows of $P$, and each question's mean readout averages the 32 rows of $AP$. Token 08 has the largest mean absolute weight change across native-token positions ($0.000441$). Each heatmap uses its own 2nd and 98th percentiles for display.}
    \label{fig:tokens}
\end{figure*}

For the chart in Fig.~\ref{fig:tokens}, both questions give the same slot masks. Changing the year and the proposed value changes $A$, shifting token 08's readout from the earlier to the later endpoint. These maps describe the native-feature term of the adapter. Attribution of the final answer would also require evaluating the projected slot features and the decoder's use of the injected embeddings.

\subsection{Evaluation protocols}
\paragraph{Paired behavioral evaluation.}
Both 27B configurations use all 80 blocks, a 32,768-token output limit and no thinking. On Chain, each supplies its own parent answers. We compute 95\% percentile intervals from 10,000 bootstrap draws within the three cohorts, keeping each chart's views, tracks and configurations together. Track intervals are pointwise.

\paragraph{Public chart suites.}
We average ChartEvo, ChartQA~\cite{chartqa}, ChartQAPro~\cite{chartqapro}, MMC~\cite{mmc} and ChartX~\cite{chartx} with equal weight. ChartEvo contains 450 numeric questions across nine ChartBench chart types~\cite{chartbench}. ChartX averages four subtasks of 1,152 requests each. We report ChartBench paired accuracy separately and calculate differences before rounding. The Qwen runs use ChartQA for selection and a nominal 512-token output limit on the public suites. Appendix~\ref{app:public} details the scoring.

\paragraph{Inference implementations.}
Base denotes the frozen backbone, and Adapter denotes the configuration of the Evidence Adapter for that backbone. The primary Qwen base runs use vLLM and the adapter runs use Transformers (version 5.5.4 for the 27B paired evaluation). The ChartEvidence and public-suite adapter runs use the same trained 27B adapter checkpoint. On the public ChartEvo and ChartX QA tasks, the 27B adapter evaluator uses rule-based answer extraction, while the base evaluator can call a second language model to extract the answer. At 9B, the inference log records whether the router inserted evidence for each request. Both GLM runs use Transformers.

\section{Adapter comparisons and backend sensitivity}
\label{app:backend}
\begin{table}[t]
\centering\small
\setlength{\tabcolsep}{4pt}
\begin{tabular}{@{}lrrr@{}}
\toprule
& vLLM & \multicolumn{2}{c}{Transformers} \\
\cmidrule(lr){2-2}\cmidrule(l){3-4}
Track & Base & Base & Adapter \\
\midrule
Update & 84.72 & 87.50 & 86.11 \\
Missing & 8.33 & 6.94 & 12.50 \\
Position & 81.94 & 83.33 & 81.94 \\
Resolution & 51.39 & 51.39 & 55.56 \\
Cue & 45.83 & 37.50 & 45.83 \\
Chain & 92.22 & 93.33 & 92.22 \\
\midrule
Six-track mean & 60.74 & 60.00 & 62.36 \\
\bottomrule
\end{tabular}
\caption{Qwen3.8-27B scores (\%) on the six blocks with complete predictions from all three configurations. Each configuration answered the same 1,560 requests from 72 element, 24 resolution/cue and 18 reasoning scenes. The adapter column uses the same predictions as the full comparison.}
\label{tab:backend_subset}
\end{table}

\paragraph{Sensitivity to the inference backend.}
On these six blocks, the adapter's six-track mean exceeds the Transformers base by 2.36 pp (paired 95\% interval $[-0.60,5.56]$) and the vLLM base by 1.62 pp (Table~\ref{tab:backend_subset}). Missing rises by 5.56 pp against Transformers and 4.17 pp against vLLM on the same 72 scenes. Across all 960 Missing scenes, the adapter scores 1.46 pp below the vLLM base. The sign therefore changes with scene coverage even when the two configurations being compared stay fixed.

\paragraph{Resolution on the full cohort.}
Each rendering contributes 320 cases. A case passes when all three responses are correct. The Transformers base combines archived and newly generated predictions with greedy decoding and thinking disabled. The additional base runs used one or two NPUs per replica. We kept outputs that reached the length limit and applied the frozen answer parser. Intervals use 10,000 chart-level percentile bootstrap draws with all three renderings kept together.

\paragraph{Resolution with the backend held fixed.}
We evaluated the base in Transformers on all 2,880 Resolution requests, reusing 216 predictions and completing the remaining 2,664 with the same 32,768-token budget. On the same 320 charts, the base passes 517 of 960 chart--rendering cases (53.85\%) and the adapter passes 536 (55.83\%). The paired difference is $+1.98$ percentage points (pp) (95\% interval $[0.00,4.06]$). Of the 19 net gains, 15 occur after interpolation, one at low resolution and three on native renderings (Table~\ref{tab:resolution_render}). The interpolated-minus-native gain difference is $+3.75$ pp, with a paired 95\% interval of $[-0.31,7.81]$.

\begin{table}[!htb]
\centering\scriptsize
\setlength{\tabcolsep}{3pt}
\begin{tabular}{@{}lrrrrr@{}}
\toprule
Rendering & Base & Adapter & Gains & Losses & $\Delta$ (pp) \\
\midrule
Low & 83 & 84 & 26 & 25 & $+0.31$ \\
Interpolated & 163 & 178 & 28 & 13 & $+4.69$ \\
Native & 271 & 274 & 5 & 2 & $+0.94$ \\
\midrule
All & 517 & 536 & 59 & 40 & $+1.98$ \\
\bottomrule
\end{tabular}
\caption{Full Resolution comparison in Transformers. Gains and losses count paired changes from base to adapter. Pointwise 95\% intervals (pp) are $[-4.06,4.69]$ for low, $[0.94,8.75]$ for interpolated and $[-0.63,2.50]$ for native renderings.}
\label{tab:resolution_render}
\end{table}

\paragraph{Exploratory six-track comparison across backends.}
Against the vLLM base, the adapter gains 61 Resolution cases and loses 38. Gains and losses are 27/18 at low resolution, 30/17 after interpolation and 4/3 on native renderings ($+2.40$ pp overall). Across all six tracks the mean difference is $+0.71$ pp (paired 95\% interval $[-0.27,1.70]$, Table~\ref{tab:selector_benchmark}). This comparison changes both the adapter and inference backend.

\begin{table}[!htb]
\centering\scriptsize
\setlength{\tabcolsep}{3.4pt}
\begin{tabular}{@{}lrrrr@{}}
\toprule
Track & Base & Adapter & $\Delta$ (pp) & Paired 95\% CI (pp) \\
\midrule
Update & 82.19 & 83.23 & $+1.04$ & $[-0.73,2.81]$ \\
Missing & 12.50 & 11.04 & $-1.46$ & $[-3.33,0.42]$ \\
Position & 83.02 & 83.44 & $+0.42$ & $[-1.46,2.29]$ \\
Resolution & 53.44 & 55.83 & $+2.40$ & $[0.31,4.48]$ \\
Cue & 44.38 & 46.25 & $+1.88$ & $[-1.88,5.62]$ \\
Chain & 88.83 & 88.83 & $0.00$ & $[-1.67,1.67]$ \\
\midrule
Six-track mean & 60.73 & 61.44 & $+0.71$ & $[-0.27,1.70]$ \\
\bottomrule
\end{tabular}
\caption{Qwen3.8-27B on all 20,800 ChartEvidence requests. Base uses vLLM and Adapter uses Transformers. Differences use unrounded scores. Paired 95\% confidence intervals use 10,000 chart-level bootstrap draws.}
\label{tab:selector_benchmark}
\end{table}

\begin{samepage}
On Missing, 36 previously failing scenes pass and 50 previously passing scenes fail, giving a net change of $-1.46$ pp. On Chain, 47 chart--view cases change in each direction, leaving the score unchanged.
\par\end{samepage}

An earlier development evaluation used the 6,720 element-cohort requests. An overlap audit found zero identical RGB images and zero identical image--question pairs between the final 27B answer-training run and the primary release. Excluding the development cohort, the Resolution, Cue and Chain mean is 62.22\% for Base and 63.64\% for Adapter ($+1.42$ pp, paired 95\% interval $[-0.10,2.98]$).

On the 1,560 requests evaluated with both configurations in Transformers, the adapter scored 2.36 pp above the base on the six-track mean, but the paired 95\% confidence interval includes zero (Appendix~\ref{app:backend}). The Missing results for the subset and full cohort use different scene coverage.

\begin{figure*}[t]
    \centering
    \includegraphics[width=.98\linewidth]{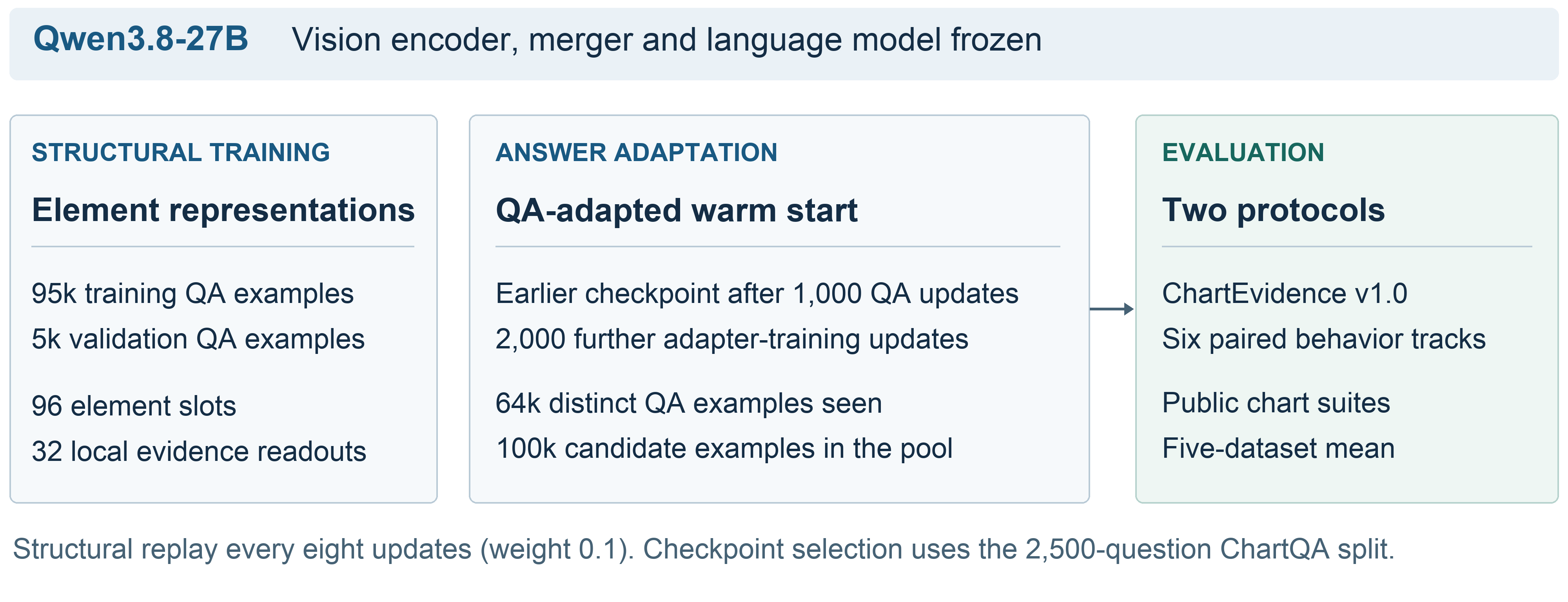}
\caption{Training and evaluation of the Qwen3.8-27B adapter. Structural pretraining precedes answer adaptation. The reported 27B run continues an answer-trained parent with structural replay every eight updates. Qwen remains frozen in both stages. The resulting adapter is compared on the six-track frozen benchmark and on public chart suites under separate protocols.}
    \label{fig:training}
\end{figure*}

\section{Public-suite scoring and additional results}
\label{app:public}
The Qwen public-suite evaluator applies each task's scoring rule to the archived rows. It uses a 5\% relative numeric tolerance on ChartQA and task-specific rules on ChartQAPro, including exact decisions for fact checking and multiple choice. On ChartX it compares normalized titles, canonical chart types, and relaxed QA answers. Its CSV score is the F1 of the multisets of nonempty cell strings, so rearranging cells need not change the score. MMC uses normalized matching across 2,126 true/false questions and 808 multiple-choice questions. A ChartBench pair passes only when both statements are answered correctly. The review materials list the source digests. Table~\ref{tab:public_breakdown} records the paired accuracy for all three backbones.
\subsection{Public-suite gains extend beyond the checkpoint-selection set}
The 27B adapter configuration scores higher on each of the four suites excluded from checkpoint selection, with a mean gain of 1.63 pp and the largest gain on ChartQAPro ($+2.95$ pp). Including ChartQA, the five-suite mean rises from 65.14\% to 66.52\% ($+1.39$ pp, Table~\ref{tab:public}). As a sensitivity check, omitting ChartEvo and all of ChartX, which include the two tasks with different answer extractors, leaves ChartQAPro and MMC. Their equally weighted mean is 61.27\% for Base and 63.06\% for Adapter ($+1.78$ pp before rounding). The Qwen public runs also differ in inference backend.

\begin{table}[!htb]
\centering\scriptsize
\setlength{\tabcolsep}{2.7pt}
\begin{tabular}{@{}lrrrr@{}}
\toprule
Suite & $n$ & Base & Adapter & $\Delta$ (pp) \\
\midrule
ChartQA (selection) & 2,500 & 88.20 & 88.60 & +0.40 \\
ChartQAPro & 1,948 & 40.17 & 43.12 & +2.95 \\
ChartEvo & 450 & 39.33 & 40.44 & +1.11 \\
MMC & 2,934 & 82.38 & 82.99 & +0.61 \\
ChartX type & 1,152 & 80.73 & 83.77 & +3.04 \\
ChartX title & 1,152 & 91.41 & 92.97 & +1.56 \\
ChartX CSV & 1,152 & 73.66 & 75.56 & +1.90 \\
ChartX QA & 1,152 & 56.60 & 57.55 & +0.95 \\
ChartX mean & 4,608 & 75.60 & 77.46 & +1.86 \\
\midrule
\textbf{Four-suite mean (held out)} & & \textbf{59.37} & \textbf{61.00} & \textbf{+1.63} \\
Five-suite mean & & 65.14 & 66.52 & +1.39 \\
\midrule
ChartBench Acc (pairs) & 8,400 & 68.57 & 73.80 & +5.23 \\
\bottomrule
\end{tabular}
\caption{Public-suite scores (\%) for Qwen3.8-27B with a vLLM base and a Transformers adapter. The four-suite mean excludes ChartQA, which was used for checkpoint selection. ChartBench Acc is a separate paired measure. The adapter path was active throughout.}
\label{tab:public}
\end{table}

\subsection{Cross-family check on GLM}
To test the adapter design on a second model family, we evaluate GLM-4.6V-Flash with and without its 33 readouts in Transformers. The adapter trains on 384 ChartQA training images for question answering, cell lookup and table reconstruction. We select the checkpoint on a separate 48-image development set. The five-suite mean rises by 1.41 pp, from 58.24\% to 59.65\%, while ChartBench paired accuracy falls by 2.82 pp (Table~\ref{tab:glm}).

\begin{table}[!htb]
\centering
\scriptsize
\setlength{\tabcolsep}{3pt}
\begin{tabular}{lrrr}
\toprule
Suite & Base & Adapter & $\Delta$ (pp) \\
\midrule
ChartEvo & 32.67 & 34.44 & +1.78 \\
ChartQA & 71.32 & 73.76 & +2.44 \\
ChartQAPro & 33.97 & 34.06 & +0.09 \\
MMC & 80.16 & 81.39 & +1.23 \\
ChartX mean & 73.10 & 74.60 & +1.50 \\
\midrule
Five-suite mean & 58.24 & 59.65 & +1.41 \\
\midrule
ChartBench Acc & 72.02 & 69.20 & $-2.82$ \\
\bottomrule
\end{tabular}
\caption{GLM-4.6V-Flash on the five public suites (\%). The evidence path appends 33 vectors. ChartX counts once in the mean and ChartBench Acc is reported separately.}
\label{tab:glm}
\end{table}

Excluding images used in a separate 900-question development screen gives a five-suite difference of $+1.49$ pp. On ChartX, the largest gain is on chart type classification ($+9.03$ pp), while CSV extraction and chart QA decline by 1.02 and 1.91 pp. On an independent test where paired charts have opposite answers, swapping their readouts leaves 235 of 240 answer polarities unchanged (Appendix~\ref{app:public}). These experiments cover GLM's public-task performance. Its response to the six ChartEvidence interventions remains unmeasured.

\subsection{Comparison across Qwen series}
On the 20,800 ChartEvidence requests, the 9B adapter configuration also scores higher on Resolution ($+1.15$ pp), but its six-track mean falls from 57.51\% to 56.77\%. In a separate public evaluation with active readouts, both Qwen backbones gain on ChartEvo, ChartQA and the ChartX mean, and 9B loses ground on ChartQAPro and MMC (Table~\ref{tab:qwen_active_public}). The two runs also differ in backbone generation and adapter training. Appendix~\ref{app:public} includes the 9B public run in which the router bypassed the readouts on every request.

\paragraph{ChartX and ChartBench across backbones.}
Table~\ref{tab:public_breakdown} gives the four ChartX component scores and the additional ChartBench result for each public-suite comparison. On ChartBench, the paired score changes by $+5.23$ pp for Qwen3.8-27B, $+0.94$ pp for the routed 9B run, and $-2.82$ pp for GLM.
\begin{table}[t]
\centering\scriptsize
\setlength{\tabcolsep}{2.3pt}
\begin{tabular}{@{}lrrrrrr@{}}
\toprule
 & \multicolumn{2}{c}{Qwen3.8-27B} & \multicolumn{2}{c}{Qwen3.5-9B} & \multicolumn{2}{c}{GLM-4.6V-Flash} \\
\cmidrule(lr){2-3}\cmidrule(lr){4-5}\cmidrule(l){6-7}
Task & Base & Adapter & Base & Adapter & Base & Adapter \\
\midrule
ChartX type  & 80.73 & 83.77 & 88.54 & 90.19 & 72.92 & 81.94 \\
ChartX title & 91.41 & 92.97 & 91.49 & 93.14 & 92.53 & 92.45 \\
ChartX CSV   & 73.66 & 75.56 & 68.61 & 69.76 & 64.96 & 63.94 \\
ChartX QA    & 56.60 & 57.55 & 61.72 & 62.76 & 61.98 & 60.07 \\
\midrule
ChartBench Acc & 68.57 & 73.80 & 66.61 & 67.55 & 72.02 & 69.20 \\
\bottomrule
\end{tabular}
\caption{Public-suite breakdown (\%). Each ChartX subtask has 1,152 requests. ChartBench counts pairs with both statements correct out of 8,400 pairs and is reported outside the five-suite mean. In the 9B run shown here the router bypassed the evidence readouts on every request.}
\label{tab:public_breakdown}
\end{table}

\paragraph{Qwen3.5-9B with routed readouts.}
The router bypassed both the local and whole-image readouts on every public-suite request. The five-suite difference of $+0.54$ pp therefore compares two inference configurations that both generated answers from the native visual tokens (Table~\ref{tab:qwen9}). ChartQAPro was 0.50 pp higher, ChartQA was unchanged and MMC was 0.07 pp lower.

\begin{table}[!htb]
\centering\scriptsize
\setlength{\tabcolsep}{3.3pt}
\begin{tabular}{@{}lrrr@{}}
\toprule
Task & Base & Adapter & $\Delta$ (pp) \\
\midrule
ChartEvo & 40.89 & 41.78 & $+0.89$ \\
ChartQA (selection) & 86.16 & 86.16 & $0.00$ \\
ChartQAPro & 36.64 & 37.13 & $+0.50$ \\
MMC & 82.75 & 82.69 & $-0.07$ \\
ChartX mean & 77.59 & 78.96 & $+1.37$ \\
\midrule
Five-suite mean & 64.81 & 65.34 & $+0.54$ \\
\midrule
ChartX type & 88.54 & 90.19 & $+1.65$ \\
ChartX title & 91.49 & 93.14 & $+1.65$ \\
ChartX CSV & 68.61 & 69.76 & $+1.15$ \\
ChartX QA & 61.72 & 62.76 & $+1.04$ \\
ChartBench Acc & 66.61 & 67.55 & $+0.94$ \\
\bottomrule
\end{tabular}
\caption{Qwen3.5-9B public-suite scores (\%). The 9B adapter router bypassed both readouts on every request in this table. The five-suite mean weights the first five rows equally. ChartBench Acc is separate.}
\label{tab:qwen9}
\end{table}

\paragraph{Active Qwen adapters in a separate public-suite evaluation.}
An earlier evaluation paired each Qwen backbone with its own trained adapter using 450 visual tokens, greedy decoding, thinking disabled and a 512-token generation limit. It used a different 9B checkpoint (SHA-256 prefix \texttt{0332ce06}) from the routed 9B run. With insertion active, both backbones scored higher on ChartEvo, ChartQA and the ChartX mean (Table~\ref{tab:qwen_active_public}). The 9B score fell on MMC and ChartQAPro. Scores use the archived evaluation rows, which retain 100 repeated IDs among the 27,292 suite rows before the separate ChartQAPro evaluation.
\begin{table}[t]
\centering\scriptsize
\setlength{\tabcolsep}{3.2pt}
\begin{tabular}{@{}lrr@{}}
\toprule
Suite & Qwen3.8-27B & Qwen3.5-9B \\
\midrule
ChartEvo & $+1.56$ & $+0.67$ \\
ChartQA & $+0.64$ & $+0.48$ \\
ChartQAPro & $+1.82$ & $-0.30$ \\
MMC & $+0.92$ & $-5.76$ \\
ChartX mean & $+0.63$ & $+0.64$ \\
\midrule
Five-suite mean & $+1.11$ & $-0.85$ \\
\bottomrule
\end{tabular}
\caption{Active-adapter minus base scores (pp) within each backbone in the earlier evaluation. Differences and means use unrounded scores.}
\label{tab:qwen_active_public}
\end{table}

\paragraph{Swapping GLM readouts across charts.}
An independent set of 120 yes/no questions pairs two charts with opposite correct answers for each question. With the question, original visual tokens and token positions fixed, replacing all 33 added embeddings by the other chart's readouts preserved the answer polarity on 235 of 240 inputs. GLM answered both charts correctly on 60/120 pairs with their own readouts and 61/120 with exchanged readouts (own minus exchanged $-0.83$ pp, paired bootstrap 95\% interval $[-4.17,2.50]$).

\section{Reproducing the frozen evaluation}
\label{app:reproduce}
\paragraph{Cross-protocol replay.}
We joined PlotQA labels and Qwen outputs by item ID in the authors' \href{https://huggingface.co/datasets/sungguk/visual-answerability/tree/e1ced6168e243ba6c9a7364d0be25bbd9763384d}{frozen release}, grouped its five views by question, and used the release parser for numeric answers and valid decisions. Before filtering we reproduced 239/1,000 missing views declared answerable and 341/1,000 groups passing all five views. The primary conditional endpoint for direct lookup is a parseable number on the missing view. The original Qwen service is labeled FP8 and the exact serving revision is unknown. The accompanying conditional replay script gives the input hashes and group counts.

The entry point in the accompanying review materials is \texttt{reproducibility/START\_HERE.md}. The guide identifies the exact archive and runner, including their digests, manifests, generators and scoring code. The verification script checks the release before evaluation. The review guide also gives one-command replays for the deletion witnesses, responses after passing Update, conditional Cue counts and public-suite tables.

The structural objective weights the mask, role, box, existence, relation, evidence, alignment and evidence-attention losses by $(2,1,5,1,0.5,1,1,0.5)$, respectively. The structural stage uses AdamW with a learning rate of $2\times10^{-4}$ and weight decay $10^{-4}$. The final 27B adapter used AdamW with a learning rate of $10^{-5}$, $(\beta_1,\beta_2)=(0.9,0.999)$, $\epsilon=10^{-8}$ and weight decay $10^{-4}$. Eight ranks accumulated four examples per update per rank, giving a global batch of 32. The learning rate warmed up linearly for 100 updates and the gradient norm was clipped at 1.

The 27B audit compared exact PNG hashes, decoded RGB images and image--question pairs against the 100,000 candidates and the 64,000 examples used in the final run. All three exact intersections were empty for both comparisons. The counts cover that answer-training pool and the final run. They do not rule out shared templates or prior exposure during backbone pretraining.
\end{document}